\documentclass[a4paper,fleqn]{cas-sc}

\usepackage[numbers]{natbib}
\usepackage[utf8]{inputenc}
\usepackage[T1]{fontenc}
\usepackage{booktabs}
\usepackage{amsfonts}
\usepackage{amsmath}
\usepackage[expansion=false]{microtype}
\usepackage{graphicx}
\usepackage{bbding}

\hypersetup{hidelinks}

\begin{document}
	
	\let\WriteBookmarks\relax
	
	\shorttitle{Lightweight Causal Modeling for Surgical Workflow Recognition}
	
	\shortauthors{W. Wang et al.}
	
	\title[mode=title]{Lightweight Causal Temporal Modeling for Online Phase and Step Recognition in Robot-Assisted Radical Prostatectomy}
	
	\author[1]{Weirong Wang}
	\cormark[1]
	\ead{weiron.wang@outlook.com}
	
	\author[2]{Mengni Xu}
	
	\author[2]{Fan Zhang}
	
	\author[3]{Gonghui Li}
	
	\author[1]{Jianjun Gu}
	
	\author[2]{Bo Pan}
	\cormark[1]
	\ead{panbo@weisebot.com}
	
	\affiliation[1]{
		organization={School of Intelligent Science and Technology, Hangzhou Institute for Advanced Study, University of Chinese Academy of Sciences (UCAS)},
		city={Hangzhou},
		postcode={310012},
		country={China}
	}
	
	\affiliation[2]{
		organization={Weisebot Co., Ltd.},
		city={Hangzhou},
		postcode={311100},
		country={China}
	}
	
	\affiliation[3]{
		organization={Department of Urology, Sir Run Run Shaw Hospital, Zhejiang University School of Medicine},
		city={Hangzhou},
		postcode={310000},
		country={China}
	}
	
	\cortext[cor1]{Corresponding authors.}

	\begin{abstract}
		Robot-assisted radical prostatectomy (RARP) is a prolonged and complex surgical procedure comprising multiple surgical phases and fine-grained operative steps. Online recognition of these workflow states can provide essential procedural context for intraoperative assistance and surgical robot task awareness. However, existing approaches often incur substantial computational costs, rely on future observations, or focus on a single level of workflow granularity. These limitations hinder their application to continuous intraoperative monitoring. To address these challenges, we propose a lightweight, strictly causal framework for joint phase and step recognition in RARP. The framework combines frame-level features extracted by a frozen visual encoder with learnable elapsed-time embeddings to capture visual and temporal cues. A shared two-layer unidirectional gated recurrent unit models temporal dependencies using only current and past observations, with two task-specific classification heads jointly predicting surgical phases and operative steps. On the GraSP dataset, the proposed framework achieved 76.93\% mAP and 66.55\% F1 for phase recognition, and 48.56\% mAP and 41.20\% F1 for step recognition. With 25.47 million parameters, the framework achieved an average end-to-end inference latency of 41.44\,ms per frame and a peak GPU memory usage of 118.49\,MiB on an NVIDIA IGX Orin edge platform equipped with a single RTX A6000 GPU. These results demonstrate the feasibility of lightweight, strictly causal surgical workflow monitoring at both phase and step levels in RARP.
	\end{abstract}
	
	\begin{keywords}
		Surgical Phase Recognition \sep
		Surgical Step Recognition \sep
		Causal Temporal Modeling \sep
		Robot-Assisted Radical Prostatectomy
	\end{keywords}
	
	\maketitle

	\section{Introduction}
	\label{sec:introduction}
	
	Advances in robotic surgery have motivated the development of intelligent systems that can assist surgeons during a procedure. Recognizing the current stage of an operation from the endoscopic video stream provides procedural context for interpreting surgical actions and determining when assistance may be relevant~\cite{maier2017,li2024surgicalworkflow}. Such contextual information may facilitate intraoperative decision-making, context-aware endoscope control, and task awareness in surgical robotic systems~\cite{wagner2021}.
	
	Surgical workflows can be described at multiple levels of semantic granularity. Surgical phases characterize broad stages of a procedure, whereas operative steps describe more specific activities performed within these stages~\cite{lalys2014,ramesh2021mtmstcn}. In robot-assisted radical prostatectomy (RARP), both levels provide clinically meaningful information about procedural progress. Phase recognition can indicate the overall surgical objective, while step recognition can provide more detailed context for interpreting ongoing actions and anticipating task-specific assistance requirements. The GraSP dataset~\cite{ayobi2025pixelwise} provides annotations at both levels, enabling the development of models for dual-granularity surgical workflow recognition.
	
	Despite recent progress in surgical video understanding, three practical challenges remain important for continuous intraoperative workflow monitoring.
	
	First, computational efficiency is essential for processing long surgical video streams. Large visual encoders and computationally intensive temporal architectures can increase inference latency, GPU usage, and deployment requirements~\cite{liu2023skit}. These costs are particularly relevant when workflow recognition operates alongside other surgical perception tasks, such as instrument segmentation, anatomical structure recognition, and robotic control. A compact recognition system should therefore balance visual representation quality with computational cost.
	
	Second, intraoperative recognition requires strict temporal causality. Retrospective video analysis can exploit future observations to resolve ambiguous visual scenes or identify procedural transitions~\cite{li2024surgicalworkflow}. During an ongoing operation, future frames and the total procedure duration are unavailable. Consequently, the prediction at each time point must depend exclusively on observations acquired up to that point. Maintaining useful temporal context under this constraint remains challenging for surgical procedures that extend over long periods.
	
	Third, joint recognition of surgical phases and steps requires modeling workflow information at different semantic and temporal granularities. Surgical phases generally persist over relatively long intervals, whereas operative steps may involve more frequent transitions and finer visual distinctions~\cite{ramesh2021mtmstcn,ayobi2025pixelwise}. Training separate models for these tasks duplicates visual and temporal computation. A shared recognition framework must capture information relevant to both tasks while accommodating their distinct classification requirements.
	
	An additional challenge arises from the visual ambiguity of surgical scenes. Similar anatomical structures, instruments, and operative actions may appear at different points in a procedure~\cite{jin2021tmrnet}. Visual observations alone may therefore provide insufficient information to distinguish workflow states. The time elapsed since the beginning of an observed procedure offers a complementary cue about procedural progress~\cite{loukas2019}. For example, visually similar observations acquired at substantially different elapsed times may correspond to different surgical phases or steps. Encoding elapsed time allows a model to learn these statistical associations without requiring knowledge of future frames or the final procedure duration.
	
	To address these challenges, we present a lightweight, strictly causal framework for online surgical phase and step recognition in RARP. The framework combines a frozen DINOv2-Small visual encoder~\cite{oquab2024dinov2} with a shared unidirectional gated recurrent unit (GRU)~\cite{cho2014learning}. A learnable elapsed-time embedding complements the visual representation with information about procedural progress. Two task-specific classification heads jointly predict the current phase and step from the shared temporal representation. During training, we employ stateful truncated backpropagation through time (TBPTT)~\cite{williams1990efficient} to preserve recurrent context across consecutive segments of long surgical videos while limiting the computational graph associated with each optimization step.
	
	The main contributions of this work are as follows.
	
	\begin{enumerate}
		
		\item \textbf{Lightweight and strictly causal surgical workflow monitoring.}
		We develop an online recognition framework that combines a compact frozen visual encoder with a shared unidirectional recurrent model. The framework processes surgical frames incrementally and maintains a fixed-dimensional recurrent state, allowing continuous workflow recognition without access to future observations or storage of the complete video history.
		
		\item \textbf{Joint phase and step recognition at two levels of granularity.}
		We integrate coarse-grained phase recognition and fine-grained step recognition within a shared temporal architecture. Task-specific classification heads and a soft hierarchical consistency objective enable the model to learn relationships between the two annotation levels while sharing visual and temporal computation.
		
	\end{enumerate}

	\section{Related Work}
	\label{sec:related-work}

	\subsection{Surgical Workflow Recognition}
	\label{sec:related-work-workflow}
	
	Surgical workflow recognition aims to identify the current procedural state from surgical video or other intraoperative signals~\cite{lalys2014}. Early deep learning approaches combined convolutional visual representations with temporal modeling to recognize surgical phases from laparoscopic videos. EndoNet and SV-RCNet demonstrated the importance of visual feature learning and sequential context for surgical workflow understanding~\cite{twinanda2017endonet,jin2018svrcnet}. Subsequent studies investigated temporal convolutional architectures, attention mechanisms, and long-range temporal representations to improve recognition performance~\cite{czempiel2020tecno,demir2023workflow}. These developments reflect the importance of temporal information in surgical scenes, where individual frames can be visually ambiguous and the interpretation of an action frequently depends on preceding observations.
	
	Surgical workflow recognition has also expanded from individual classification tasks toward multi-granularity and multi-task learning. TAPIR and TAPIS combine phase and step recognition with additional surgical perception tasks on RARP data~\cite{valderrama2022holistic,ayobi2025pixelwise}. MTMS-TCN performs joint phase and step recognition for gastric bypass surgery using a shared multi-stage temporal convolutional architecture~\cite{ramesh2021mtmstcn}.
	
	These studies establish that related workflow labels can be learned within a common architecture. However, phase and step recognition involve different levels of semantic abstraction and different temporal characteristics. Their joint prediction requires a representation that supports both broad procedural understanding and fine-grained activity discrimination.

	\subsection{Online and Causal Temporal Modeling}
	\label{sec:related-work-causality}
	
	Offline surgical workflow recognition can exploit information from an entire video or a temporal window that includes future frames~\cite{li2024surgicalworkflow}. Although future observations may help resolve uncertain predictions, their use limits the applicability of such methods to ongoing surgical procedures.
	
	For online workflow recognition, the prediction at time $t$ must satisfy the causal constraint
	
	\begin{equation}
		\hat{y}_t=f(x_1,x_2,\ldots,x_t),
		\label{eq:causal-prediction}
	\end{equation}
	
	where $x_t$ denotes the observation available at time $t$ and $\hat{y}_t$ denotes the corresponding prediction. Future observations $x_{t+1},\ldots,x_T$ are unavailable when the prediction is generated.
	
	Causal temporal convolutional networks, including TeCNO and MTMS-TCN, model historical information using dilated causal convolutions~\cite{czempiel2020tecno,ramesh2021mtmstcn}. Their temporal receptive fields are determined by the architecture and dilation configuration. Recurrent neural networks provide another approach by recursively updating a hidden state as new observations arrive.
	
	Recent studies have investigated architectures for modeling longer temporal dependencies in surgical videos~\cite{jin2021tmrnet,liu2025lovit,perez2024must}. State-space approaches such as SurgicalMamba have further explored efficient sequential modeling for surgical workflow recognition~\cite{oh2026surgicalmamba}.
	
	The GRU~\cite{cho2014learning} provides a compact recurrent architecture in which gating mechanisms regulate the retention and incorporation of temporal information. A unidirectional GRU naturally satisfies the causal inference constraint and updates a fixed-dimensional hidden state at each time step. These properties make it suitable for continuous surgical workflow monitoring, particularly when the computational cost of each incoming observation must remain independent of the elapsed video length. Training recurrent models on complete surgical procedures can nevertheless be computationally demanding. TBPTT~\cite{williams1990efficient} limits the temporal extent of gradient propagation by dividing long sequences into shorter computational segments. Carrying recurrent states across consecutive segments preserves forward temporal continuity during training while controlling the size of the computational graph.

	\subsection{Efficient Surgical Workflow Recognition}
	\label{sec:related-work-efficiency}
	
	Computational efficiency is an important consideration in continuous surgical workflow monitoring, particularly when processing long video streams under limited computational resources. Previous studies have explored efficient feature aggregation, temporal modeling, and compact network architectures. Trans-SVNet aggregates spatial and temporal embeddings through a Transformer architecture that enables parallel computation and high inference throughput~\cite{gao2021transsvnet}. SKiT employs a cumulative key pooling mechanism to retain salient historical information, keeping the computational cost of updating historical features independent of video length~\cite{liu2023skit}. Li et al.~\cite{li2026efficient} combined a compact Transformer encoder with a bidirectional GRU to reduce model size and computational cost while maintaining competitive phase recognition performance.
	
	Beyond architectural efficiency, the practical deployment of surgical workflow recognition systems requires consideration of hardware constraints and inference latency. Choksi et al.~\cite{choksi2023bringing} deployed a phase recognition model on an NVIDIA Jetson Xavier NX and evaluated its real-time performance during robotic inguinal hernia repair. Their study demonstrated the feasibility of edge-based workflow recognition in an operating room setting.
	
	While these studies have advanced efficient surgical phase recognition, the computational efficiency of joint phase and step recognition under strict causal constraints remains less explored. Our work addresses this problem through a lightweight architecture that shares visual and temporal computation across both tasks. We further evaluate its deployment efficiency in terms of parameter count, end-to-end inference latency, and peak GPU memory usage.

	\section{Method}
	\label{sec:method}
	
	\subsection{Overall Framework}
	\label{sec:overall-framework}
	
	We consider online surgical workflow recognition from a chronologically ordered sequence of endoscopic video frames $X=(x_1,x_2,\ldots,x_T)$. At each time step $t$, the model predicts the current surgical phase and operative step using the visual observations and timestamps available up to that point.
	
	The proposed framework consists of four components: a frozen DINOv2-Small visual encoder, a learnable elapsed-time encoder, a shared unidirectional GRU, and two task-specific classification heads. The visual encoder captures the appearance of the current surgical scene, while the elapsed-time encoder provides a complementary cue about procedural progress. The GRU integrates these inputs with the preceding recurrent state to produce a shared temporal representation for both recognition tasks.
	
	Let $\tau_t$ denote the timestamp of frame $x_t$. The joint prediction can be expressed as
	
	\begin{equation}
		\left(
		\hat{y}^{\mathrm{phase}}_t,
		\hat{y}^{\mathrm{step}}_t
		\right)
		=
		F_{\theta}
		\left(
		x_{1:t},\tau_{1:t}
		\right),
		\label{eq:joint-causal-prediction}
	\end{equation}
	
	where $F_{\theta}$ denotes the recognition framework parameterized by $\theta$. Neither future frames nor the total procedure duration are required.
	
	The framework shares visual feature extraction and temporal modeling across both tasks. Its task-specific components operate on the same recurrent representation, allowing phase and step predictions to be generated in a single forward pass.

	For each frame $x_t$, a frozen pretrained DINOv2-Small encoder~\cite{oquab2024dinov2} extracts a frame-level feature vector $f_t$:
	
	\begin{equation}
		f_t=E_{\mathrm{DINOv2\text{-}Small}}(x_t),
		\qquad
		f_t\in\mathbb{R}^{384}.
		\label{eq:visual-encoder}
	\end{equation}
	
	The parameters of the visual encoder remain fixed during training. This design allows frame-level features to be precomputed and reused during optimization of the temporal recognition model.
	
	We apply layer normalization~\cite{ba2016}, linear projection, GELU activation~\cite{gelu2016}, and dropout~\cite{dropout2014} to map the original visual feature to a 512-dimensional representation:
	
	\begin{equation}
		v_t=
		\operatorname{Dropout}\!\left(
		\operatorname{GELU}\!\left(
		W_v\operatorname{LN}(f_t)+b_v
		\right)
		\right),
		\qquad
		v_t\in\mathbb{R}^{512},
		\label{eq:visual-projection}
	\end{equation}
	
	where $W_v$ and $b_v$ denote the learnable projection weights and bias.
	
	The compact visual encoder limits the size of the visual backbone, while the trainable projection adapts its pretrained representations to the surgical workflow recognition tasks.
	
	Surgical workflow recognition requires information about both the current visual scene and preceding surgical activities. We use a shared two-layer unidirectional GRU~\cite{cho2014learning} to integrate these observations sequentially.
	
	At each time step, the GRU receives the fused input $u_t$ and the preceding hidden state $H_{t-1}$:
	
	\begin{equation}
		H_t=
		\operatorname{GRU}(u_t,H_{t-1}),
		\qquad
		h_t=H_t^{(2)},
		\label{eq:gru-update}
	\end{equation}
	
	where $H_t$ contains the hidden states of both GRU layers and $h_t\in\mathbb{R}^{512}$ denotes the output of the second layer.
	
	Each GRU layer contains 512 hidden units. The hidden states are initialized to zero at the beginning of each surgical case and updated in chronological order as new observations arrive. The unidirectional recurrence ensures that $h_t$ depends exclusively on information available through time $t$. The model can therefore generate predictions immediately after processing each incoming observation. The recurrent state has a fixed dimensionality determined by the number of layers and hidden units. Consequently, the amount of temporal state retained during inference is independent of the number of previously processed frames. This property is particularly relevant for continuous monitoring of long surgical procedures.
	
	Sharing the recurrent encoder between phase and step recognition also avoids duplicated temporal feature extraction. Both tasks contribute to the optimization of the shared representation through their respective classification objectives.

	Surgical phases and operative steps describe complementary aspects of procedural progress. Phase recognition requires discrimination between broad surgical stages, whereas step recognition requires finer distinctions between operative activities.
	
	We employ two task-specific classification heads operating on the shared temporal representation $h_t$. The phase head predicts one of $P=11$ surgical phases, and the step head predicts one of $S=21$ operative steps.
	
	The corresponding logits are expressed as
	
	\begin{align}
		z_t^{\mathrm{phase}}
		&=
		g_{\mathrm{phase}}(h_t),
		\qquad
		z_t^{\mathrm{phase}}\in\mathbb{R}^{P},
		\\
		z_t^{\mathrm{step}}
		&=
		g_{\mathrm{step}}(h_t),
		\qquad
		z_t^{\mathrm{step}}\in\mathbb{R}^{S},
		\label{eq:dual-heads}
	\end{align}
	
	where $g_{\mathrm{phase}}$ and $g_{\mathrm{step}}$ denote the two task-specific classification functions.
	
	The predicted class probabilities are
	
	\begin{align}
		\pi_t^{\mathrm{phase}}
		&=
		\operatorname{softmax}
		(z_t^{\mathrm{phase}}),
		\\
		\pi_t^{\mathrm{step}}
		&=
		\operatorname{softmax}
		(z_t^{\mathrm{step}}).
		\label{eq:class-probabilities}
	\end{align}
	
	The final predictions are obtained by selecting the classes with the highest probabilities:
	
	\begin{align}
		\hat{y}_t^{\mathrm{phase}}
		&=
		\arg\max_{p}
		\pi_{t,p}^{\mathrm{phase}},
		\\
		\hat{y}_t^{\mathrm{step}}
		&=
		\arg\max_{s}
		\pi_{t,s}^{\mathrm{step}}.
		\label{eq:final-predictions}
	\end{align}
	
	The two heads retain separate decision functions for the two recognition tasks. Their shared input enables both predictions to benefit from the same observed surgical history, while task-specific supervision allows the classification functions to accommodate differences in semantic granularity.	
	
	\begin{figure}[pos=htbp]
		\centering
		\includegraphics[width=\linewidth]{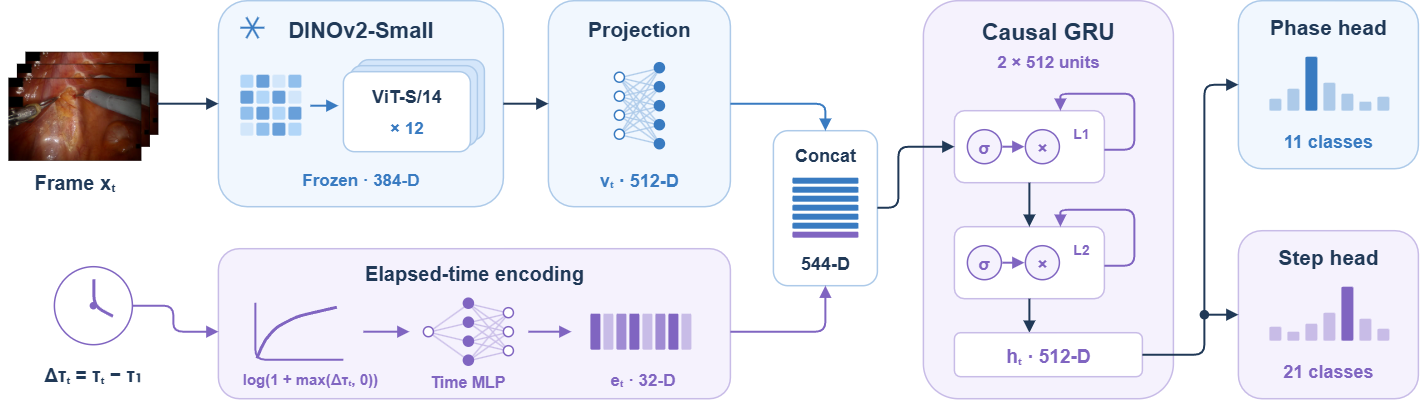}
		\caption{Overall architecture of the proposed lightweight causal framework for online surgical phase and step recognition. A frozen DINOv2-Small encoder extracts frame-level visual features, which are projected and concatenated with learnable elapsed-time embeddings. A shared two-layer unidirectional GRU processes the resulting sequence and updates its recurrent state incrementally. Two task-specific classification heads predict the current surgical phase and operative step from the shared temporal representation. All predictions depend exclusively on the current and preceding observations.}
		\label{fig:overall_framework}
	\end{figure}

	Surgical videos can contain thousands of sampled frames, making backpropagation through an entire procedure computationally expensive. Training on independently sampled segments reduces the computational requirements but interrupts recurrent context whenever a segment begins. We adopt the truncated backpropagation through time (TBPTT) technique~\cite{williams1990efficient} with stateful processing of consecutive video segments. This training strategy preserves the forward continuity of recurrent representations while limiting gradient propagation to individual segments.
	
	During training, we partition each surgical case into consecutive, non-overlapping segments $C_1,C_2,\ldots,C_N$, with a standard segment length of 256 sampled frames. A minibatch contains two parallel case streams. Each batch row remains assigned to one case for the lifetime of its stream group, and the corresponding segments are emitted in chronological order. Stream groups may be shuffled between epochs, while the temporal ordering within each case is preserved.
	
	Let $H_i^{\mathrm{final}}$ denote the final GRU hidden state of segment $C_i$. The initial hidden state of the next segment is
	
	\begin{equation}
		H_{i+1}^{\mathrm{init}}
		=
		\operatorname{detach}\!\left(
		H_i^{\mathrm{final}}
		\right).
		\label{eq:state-carryover}
	\end{equation}
	
	The $\operatorname{detach}(\cdot)$ operation preserves the numerical values of the recurrent state and removes its connection to the preceding computational graph. Consequently, the forward computation of a segment can incorporate information accumulated during earlier segments of the same surgical case. Gradients associated with the current segment are restricted to its own computational graph. After each optimization step, the final recurrent state is detached before being passed to the next segment. At the beginning of a new surgical case, all recurrent hidden states are reset to zero.
	
	The first 32 sampled frames of the initial segment serve as a burn-in interval for each case. These frames update the GRU hidden state but do not contribute to the supervised training loss. Burn-in is applied once at the beginning of each stateful case stream. This training strategy enables the recurrent model to process long surgical sequences with a bounded backpropagation window while maintaining chronological continuity across segment boundaries.

	Online inference follows a strictly causal, frame-by-frame 
	procedure. At the beginning of each surgical case, the GRU 
	hidden states are initialized to zero, and the timestamp of 
	the first observed frame serves as the temporal reference. 
	For each incoming frame, the projected visual feature extracted 
	by the frozen DINOv2-Small encoder is concatenated with the 
	corresponding elapsed-time embedding to update the shared GRU 
	hidden states. The resulting temporal representation is then 
	passed to two task-specific classification heads to jointly 
	predict the current surgical phase and operative step. 
	This formulation enables online recognition using only current 
	and past observations, without requiring knowledge of the total 
	procedure duration or retrospective sequence refinement.
	
	Let $L$ denote the number of recurrent layers, $D$ the hidden 
	dimension, and $T$ the number of processed frames. Since the 
	observed history is summarized in fixed-size recurrent states, 
	the storage complexity of the temporal model is 
	$\mathcal{O}(LD)$, independent of $T$. With fixed model 
	dimensions and input resolution, the computational cost per 
	frame remains $\mathcal{O}(1)$ with respect to sequence length, 
	yielding a total computational complexity of $\mathcal{O}(T)$. 
	By sharing visual feature extraction and temporal modeling 
	across both tasks, the framework further avoids redundant 
	computation, supporting continuous phase and step recognition 
	over long surgical video streams.
	
	\begin{figure}[pos=htbp]
		\centering
		\includegraphics[width=\linewidth]{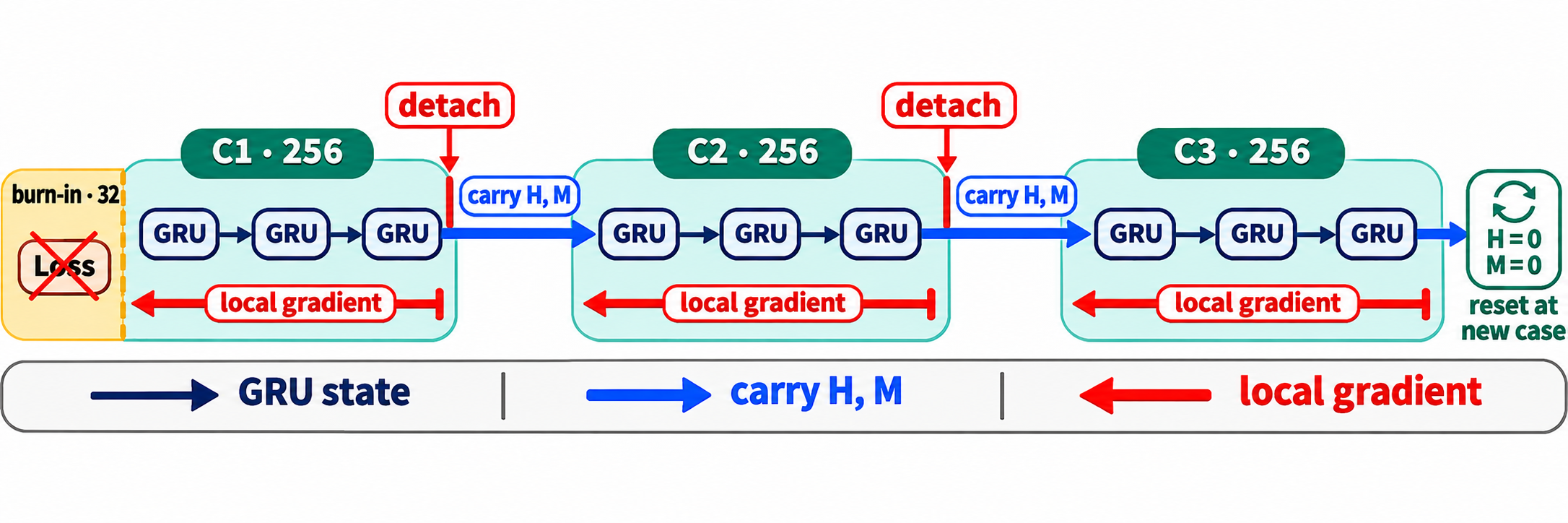}
		\caption{Stateful training with truncated backpropagation through time. The GRU hidden states are carried forward between consecutive segments of the same surgical case, while gradients are truncated at each segment boundary. The initial frames of each case provide a burn-in interval, and recurrent states are reset when a new case begins.}
		\label{fig:TBPTT}
	\end{figure}

	\subsection{Causal Elapsed-Time Encoding}
	\label{sec:causal-time-encoding}
	
	Visually similar surgical scenes may correspond to different workflow states depending on when they occur during a procedure. For example, similar instrument configurations or anatomical views may appear during multiple stages of an operation. A recognition model relying exclusively on visual appearance must distinguish these states through their visual and sequential context.
	
	To provide an explicit cue about procedural progress, we incorporate the time elapsed since the beginning of the observed sequence. Let $\tau_t$ denote the timestamp of the current frame and $\tau_1$ the timestamp of the first annotated frame of the corresponding case. The elapsed time is computed as
	
	\begin{equation}
		\Delta\tau_t=\tau_t-\tau_1.
		\label{eq:elapsed-time}
	\end{equation}
	
	We apply a logarithmic transformation
	
	\begin{equation}
		d_t=\log\!\left(
		1+\max(\Delta\tau_t,0)
		\right)
		\label{eq:log-time}
	\end{equation}
	
	to compress the numerical range of elapsed times in long procedures.
	
	A two-layer multilayer perceptron (MLP) maps the transformed scalar to a 32-dimensional embedding:
	
	\begin{equation}
		e_t=
		W_{\tau,2}
		\operatorname{GELU}\!\left(
		W_{\tau,1}d_t+b_{\tau,1}
		\right)
		+b_{\tau,2},
		\qquad
		e_t\in\mathbb{R}^{32},
		\label{eq:time-embedding}
	\end{equation}
	
	where $W_{\tau,1}$, $W_{\tau,2}$, $b_{\tau,1}$, and $b_{\tau,2}$ are learnable parameters.
	
	The time embedding is learned jointly with the temporal model and classification heads. This allows the model to associate elapsed time with the likelihood of different workflow states while integrating the visual evidence available at each time step.
	
	We concatenate the visual representation and the elapsed-time embedding:
	
	\begin{equation}
		u_t=[v_t;e_t],
		\qquad
		u_t\in\mathbb{R}^{544}.
		\label{eq:feature-fusion}
	\end{equation}
	
	The resulting representation provides both visual and temporal information to the recurrent encoder.
	
	Importantly, the elapsed-time embedding requires only the current timestamp and a previously established starting timestamp. It does not depend on the final duration of the procedure, future surgical events, or future video frames. The time encoding therefore satisfies the causal requirements of online recognition.
	
	Because surgical durations vary across patients and procedures~\cite{twinanda2019}, elapsed time is treated as a learned contextual cue. The model remains free to adapt its predictions according to the observed visual sequence and recurrent state.
	
	\subsection{Joint Training Objective}
	\label{sec:training-objective}
	
	The training objective combines phase and step classification losses with a soft hierarchical consistency loss and a temporal smoothing loss:
	
	\begin{equation}
		\mathcal{L}
		=
		\mathcal{L}_{\mathrm{phase}}
		+
		\mathcal{L}_{\mathrm{step}}
		+
		\lambda_h\mathcal{L}_{\mathrm{hierarchy}}
		+
		\lambda_s\mathcal{L}_{\mathrm{smooth}},
		\label{eq:total-loss}
	\end{equation}
	
	where $\lambda_h$ and $\lambda_s$ control the contributions of hierarchical consistency and temporal smoothing, respectively.
	
	Both classification losses update the shared visual projection, elapsed-time encoder, and recurrent encoder, together with their corresponding classification heads.

	\subsubsection{Hierarchical Consistency Loss}
	
	Surgical phases and steps are related through the structure of the surgical workflow. Certain operative steps occur more frequently within particular phases. We use the statistical relationships between phase and step labels in the training set to encourage compatible joint predictions.
	
	Let $n_{p,s}$ denote the number of training frames labeled with phase $p$ and step $s$. We apply additive smoothing and normalize each phase row by its largest count:
	
	\begin{equation}
		C_{p,s}
		=
		\frac{n_{p,s}+1}
		{\max_{s'}(n_{p,s'}+1)}.
		\label{eq:compatibility}
	\end{equation}
	
	The resulting value $C_{p,s}\in(0,1]$ represents a soft compatibility score between phase $p$ and step $s$. The compatibility matrix is constructed exclusively from the corresponding training cases.
	
	For the set $\Omega$ of valid supervised positions after masking and burn-in, the hierarchical consistency loss is defined as
	
	\begin{equation}
		\mathcal{L}_{\mathrm{hierarchy}}
		=
		-\frac{1}{|\Omega|}
		\sum_{t\in\Omega}
		\log\!\left(
		\max\!\left(
		\sum_{p=1}^{P}
		\sum_{s=1}^{S}
		\pi_{t,p}^{\mathrm{phase}}
		C_{p,s}
		\pi_{t,s}^{\mathrm{step}},
		10^{-7}
		\right)
		\right).
		\label{eq:hierarchy-loss}
	\end{equation}
	
	This objective encourages the model to assign probability mass to phase--step combinations that are statistically compatible in the training data. Additive smoothing preserves nonzero compatibility scores for combinations that are infrequent or absent from the training set.
	
	The hierarchical consistency term is applied during training. Both classification heads generate predictions directly from the shared temporal representation during inference.

	\subsubsection{Temporal Smoothing Loss}
	
	Surgical workflow states generally persist across consecutive observations. However, frame-level predictions may fluctuate within a continuous surgical activity because of changes in illumination, camera movement, occlusion, or instrument appearance~\cite{li2024surgicalworkflow}.
	
	To encourage temporal consistency while preserving annotated workflow transitions, we apply a smoothing term within ground-truth segments.
	
	We define the valid adjacent positions for the two tasks as
	
	\begin{align}
		\Omega_{\mathrm{phase}}
		&=
		\{
		t:t-1,t\in\Omega,\,
		y_t^{\mathrm{phase}}
		=
		y_{t-1}^{\mathrm{phase}}
		\},
		\\
		\Omega_{\mathrm{step}}
		&=
		\{
		t:t-1,t\in\Omega,\,
		y_t^{\mathrm{step}}
		=
		y_{t-1}^{\mathrm{step}}
		\}.
		\label{eq:smoothing-sets}
	\end{align}
	
	The temporal smoothing loss is
	
	\begin{equation}
		\begin{aligned}
			\mathcal{L}_{\mathrm{smooth}}
			={}&
			\frac{1}{|\Omega_{\mathrm{phase}}|}
			\sum_{t\in\Omega_{\mathrm{phase}}}
			\left\|
			\pi_t^{\mathrm{phase}}
			-
			\pi_{t-1}^{\mathrm{phase}}
			\right\|_2^2
			\\
			&+
			\frac{1}{|\Omega_{\mathrm{step}}|}
			\sum_{t\in\Omega_{\mathrm{step}}}
			\left\|
			\pi_t^{\mathrm{step}}
			-
			\pi_{t-1}^{\mathrm{step}}
			\right\|_2^2,
		\end{aligned}
		\label{eq:smoothing-loss}
	\end{equation}
	
	where a term associated with an empty set is defined as zero.
	
	The smoothing objective is computed separately for the two annotation levels. This allows phase and step predictions to follow their respective temporal boundaries and avoids directly penalizing changes across annotated transitions.

	\section{Experiments}
	\label{sec:experiments}

	\subsection{Experimental Setup and Dataset}
	\label{sec:setup-and-dataset}

	\subsubsection{Experimental Setup}
	\label{sec:experimental-setup}
	
	The proposed framework was implemented in PyTorch 2.6.0~\cite{pytorch2019} and trained on a single NVIDIA H100 GPU with 80\,GiB of memory. A frozen pretrained DINOv2-Small encoder~\cite{oquab2024dinov2} extracted 384-dimensional frame-level visual features, which were projected to 512 dimensions and concatenated with 32-dimensional elapsed-time embeddings. The resulting 544-dimensional features were processed by a shared two-layer unidirectional GRU with 512 hidden units per layer and an inter-layer dropout rate of 0.4. The two classification heads produced logits for 11 surgical phases and 21 operative steps, respectively. The complete framework contained approximately 25.47 million parameters, comprising 22.06 million parameters in the frozen visual encoder and 3.41 million parameters in the remaining recognition module.
	
	We trained the recognition module using AdamW~\cite{adamw2019} with a batch size of 2, an initial learning rate of $2\times10^{-4}$, and a weight decay of 0.001. The learning rate schedule consisted of two warm-up epochs followed by cosine annealing~\cite{sgdr2017}. Gradient clipping~\cite{pascanu2013} with a threshold of 1.0 and bfloat16 mixed-precision training were employed throughout optimization.
	
	Both classification tasks used cross-entropy loss with a label smoothing~\cite{szegedy2016} factor of 0.1. To mitigate class imbalance and disparities in segment duration, we combined class weights derived from the effective number of training samples per class~\cite{cui2019classbalanced} with segment-balancing weights determined by the lengths of complete contiguous segments. The hierarchical consistency and temporal smoothing losses were assigned weights of $\lambda_h=0.1$ and $\lambda_s=0.05$, respectively. During training, the cached visual features were augmented by adding Gaussian noise with a standard deviation of 0.02 and randomly dropping feature dimensions with a probability of 0.05. Both augmentation operations were disabled during validation and testing.
	
	To determine the training duration without accessing the test set, we performed four-fold cross-validation on the eight official training cases, using six cases for optimization and two for validation in each fold. Each fold was trained for 80 epochs, and the optimal training duration was determined by minimizing the mean validation loss across the four folds:
	
	\begin{equation}
		e^{*}
		=
		\underset{1\leq e\leq80}{\arg\min}
		\frac{1}{4}
		\sum_{f=1}^{4}
		\mathcal{L}^{(f)}_{\mathrm{val}}(e),
		\label{eq:epoch-selection}
	\end{equation}
	
	where $\mathcal{L}^{(f)}_{\mathrm{val}}(e)$ denotes the validation loss of fold $f$ at epoch $e$. After model selection, the final model was trained from scratch on all eight training cases for $e^{*}$ epochs, and the resulting checkpoint was evaluated on the five official test cases.
	
	To account for variability in stochastic training, we conducted three independent runs of the proposed framework and each of the five ablation variants (visual-only, time-only, phase-only, step-only, and without stateful TBPTT) using random seeds 3301, 3407, and 3511. All configurations followed the same data partition and evaluation protocol.
	
	Following the evaluation protocol of the original GraSP study~\cite{ayobi2025pixelwise}, we evaluated surgical phase and operative step recognition separately using mean average precision (mAP) and video-wise F1 on frames sampled at 1\,fps. For mAP, non-interpolated one-vs-rest average precision was computed for each class present in the pooled test frames and subsequently averaged across classes:
	
	\begin{equation}
		\mathrm{mAP}
		=
		\frac{1}{|\mathcal{C}|}
		\sum_{c\in\mathcal{C}}
		\mathrm{AP}_c,
		\label{eq:map}
	\end{equation}
	
	where $\mathcal{C}$ denotes the set of classes present in the pooled test annotations and $\mathrm{AP}_c$ is the average precision of class $c$. For video-wise F1, we first computed the macro-averaged F1 score within each surgical video and then averaged the resulting scores across all test videos:
	
	\begin{equation}
		\mathrm{F1}_{\mathrm{video}}
		=
		\frac{1}{V}
		\sum_{v=1}^{V}
		\frac{1}{|\mathcal{C}_v|}
		\sum_{c\in\mathcal{C}_v}
		\mathrm{F1}_{v,c},
		\label{eq:videowise-f1}
	\end{equation}
	
	where $V=5$ denotes the number of test videos, $\mathcal{C}_v$ denotes the set of classes evaluated in video $v$, and $\mathrm{F1}_{v,c}$ is the class-specific F1 score for class $c$ in that video. This aggregation assigns equal weight to each surgical case regardless of its duration. Throughout this paper, Phase F1 and Step F1 refer to the corresponding video-wise F1 scores. Both mAP and video-wise F1 are expressed as percentages and computed independently for each run. Unless otherwise specified, recognition results for the proposed framework and its ablation variants are reported as the mean $\pm$ sample standard deviation (SD) across the three independent runs.
	
	Computational efficiency was assessed in terms of total parameter count, average end-to-end inference latency per frame, and peak GPU memory usage. To evaluate the framework under edge computing conditions, inference latency and peak GPU memory usage were measured on an NVIDIA IGX Orin platform equipped with a single NVIDIA RTX A6000 GPU.

	\subsubsection{Dataset and Splits}
	\label{sec:dataset}
	
	We conducted our experiments on GraSP~\cite{ayobi2025pixelwise}, a dataset of 13 complete RARP cases. GraSP provides workflow annotations at two levels of granularity, with 11 surgical phases and 21 surgical steps. Phase labels describe high-level states of the surgical workflow, whereas step labels capture finer-grained operative activities. The availability of both annotation levels enables evaluation of joint workflow recognition within a shared model. After preprocessing, the training and test sets comprised 73,619 and 42,897 annotated frames, respectively.
	
	We followed the official case-level split specified in the GraSP annotation files. The eight training cases were CASE001, CASE002, CASE003, CASE004, CASE007, CASE014, CASE015, and CASE021. The five test cases were CASE041, CASE047, CASE050, CASE051, and CASE053. Assigning each surgical case entirely to one split prevented overlap of adjacent frames and surgical scenes from the same procedure between the training and test sets. The cross-validation construction and final-epoch selection rule are described in Section~\ref{sec:experimental-setup}.
	
	We constructed a case-level index from the annotation files and loaded images according to their original frame indices. Source timestamps were expressed in seconds and computed by dividing the original frame index by 30\,fps. The annotated inputs were spaced by 30 original frames, giving an effective model sampling rate of 1\,fps. We retained sampled frames with valid GraSP annotations for both phase and step recognition. Elapsed time was measured in seconds relative to the timestamp of the first retained frame of each case.
	
	Each frame was resized using bicubic interpolation to a shorter side of 256 pixels and then center-cropped to $224\times224$ pixels. We precomputed and cached DINOv2-Small features by case for temporal-model training and cached-feature evaluation. Each cached feature was computed independently from its corresponding frame. During inference, each case was processed chronologically from its first retained frame to its final retained frame. The recurrent hidden states were reset at case boundaries and maintained throughout each individual case.

	\subsection{Comparison with Existing Methods}
	\label{sec:comparison}
	
	Table~\ref{tab:grasp-comparison} compares the proposed framework with TAPIR~\cite{valderrama2022holistic,ayobi2025pixelwise}, TAPIS~\cite{ayobi2025pixelwise}, MuST~\cite{perez2024must}, SurgicalMamba~\cite{oh2026surgicalmamba}, and Causal MS-TCN on GraSP in terms of recognition performance, model size, and inference causality. We obtained the TAPIR and TAPIS results from the original GraSP study~\cite{ayobi2025pixelwise} and the MuST and SurgicalMamba results from their respective publications~\cite{perez2024must,oh2026surgicalmamba}. We independently reproduced Causal MS-TCN~\cite{mstcn2019,czempiel2020tecno} on GraSP as a causal temporal convolutional baseline. The Causal column indicates whether each prediction uses only current and preceding observations.
	
	\begin{table}[pos=htbp]
		\centering
		\caption{Comparison of surgical workflow recognition methods on GraSP. Recognition scores are reported as percentages. Phase F1 and Step F1 denote video-wise F1. Results for the proposed framework are reported as mean $\pm$ standard deviation across three independent random seeds. Parameter counts are expressed in millions.}
		\label{tab:grasp-comparison}
		
		\small
		\setlength{\tabcolsep}{4pt}
		\renewcommand{\arraystretch}{1.15}
		
		\begin{tabular*}{\linewidth}
			{@{\extracolsep{\fill}}lrrrrrc@{}}
			\toprule
			Method
			& Phase mAP
			& Phase F1
			& Step mAP
			& Step F1
			& Params. (M)
			& Causal \\
			\midrule
			TAPIR
			& 72.59
			& 58.62
			& 50.24
			& 43.82
			& 36
			& \XSolidBrush \\
			TAPIS
			& 76.72
			& 63.42
			& 52.01
			& 45.78
			& 44
			& \XSolidBrush \\
			MuST
			& 79.14
			& --
			& --
			& --
			& 68
			& \XSolidBrush \\
			\midrule
			SurgicalMamba
			& 77.70
			& --
			& --
			& --
			& 198.56
			& \Checkmark \\
			Causal MS-TCN$^{\dagger}$
			& 61.94
			& 61.99
			& 33.16
			& 38.47
			& 23.64
			& \Checkmark \\
			\textbf{Ours (DINOv2-Small)}
			& $76.93 \pm 0.87$
			& $66.55 \pm 3.46$
			& $48.56 \pm 0.46$
			& $41.20 \pm 2.73$
			& 25.47
			& \Checkmark \\
			\bottomrule
		\end{tabular*}
		
		\vspace{2pt}
		
		\begin{minipage}{\linewidth}
			\footnotesize
			$^{\dagger}$ Reproduced by the authors.
			All other baseline results were obtained directly from
			the corresponding original publications.
			A dash indicates an unavailable result.
		\end{minipage}
	\end{table}
	
	The proposed framework achieved a mean phase mAP of $76.93 \pm 0.87$\% and a video-wise phase F1 of $66.55 \pm 3.46$\%. For step recognition, it achieved $48.56 \pm 0.46$\% mAP and $41.20 \pm 2.73$\% video-wise F1, with a total model size of 25.47 million parameters. Compared with the reproduced Causal MS-TCN baseline, the proposed framework achieved higher mean recognition scores across all four metrics. Phase mAP and phase F1 increased by 14.99 and 4.56 percentage points, respectively, while step mAP and step F1 increased by 15.40 and 2.73 percentage points, respectively. These improvements were obtained with an additional 1.83 million parameters.
	
\begin{figure}[pos=htbp]
		\centering
		\includegraphics[width=\linewidth]{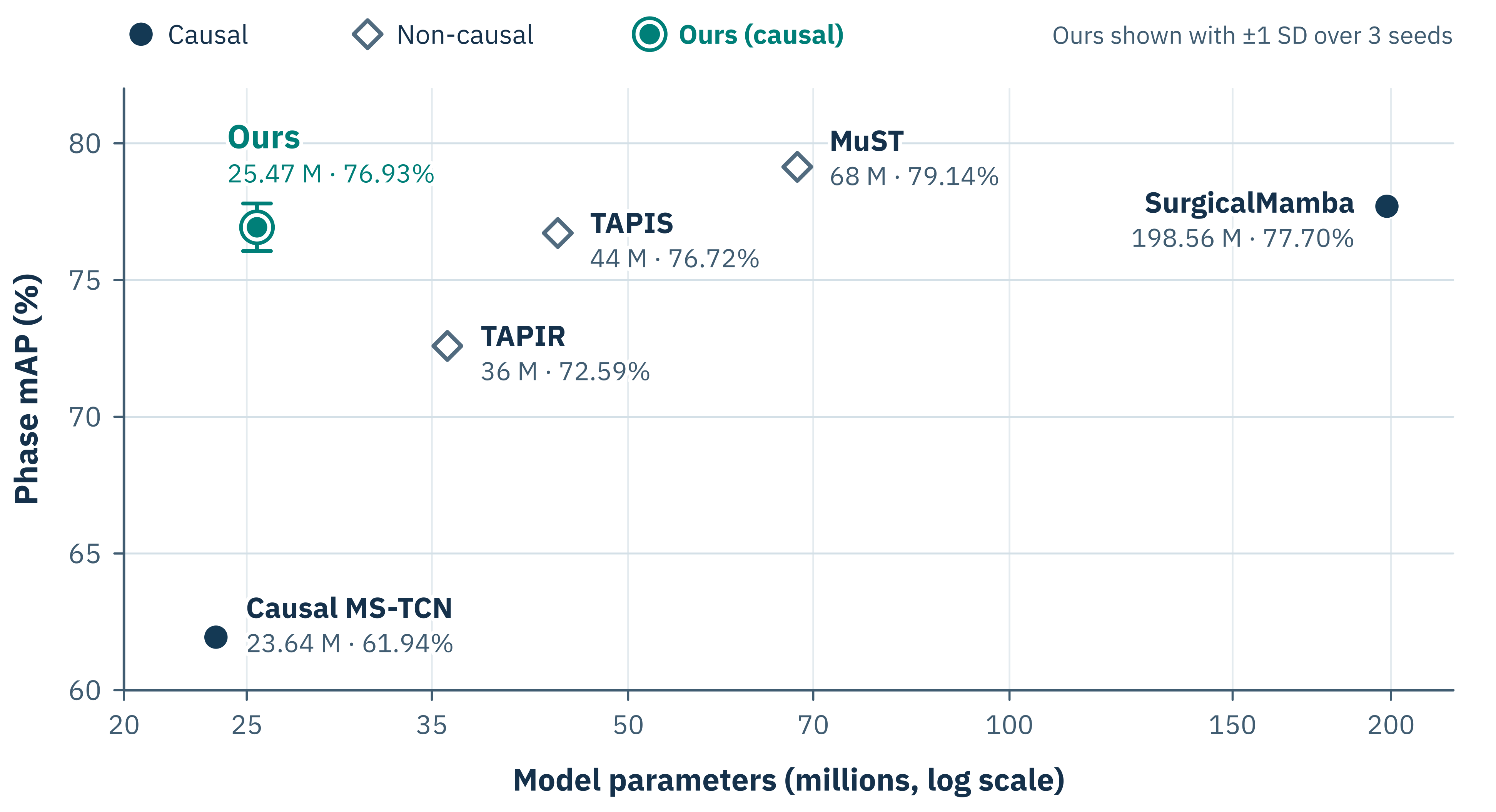}
		\caption{Phase recognition mAP versus total model parameter count on the GraSP dataset. The comparison illustrates the relationship between recognition performance and model size under different inference protocols.}
		\label{fig:phase_map_params}
	\end{figure}

	Figure~\ref{fig:phase_map_params} places these results in the context of model size. MuST achieved the highest phase mAP in Table~\ref{tab:grasp-comparison} (79.14\%). The proposed framework trailed MuST by 2.21 percentage points while using 62.54\% fewer parameters. Among causal methods, the gap to SurgicalMamba narrowed to 0.77 percentage points, with 87.17\% fewer parameters. The proposed framework also generated step predictions in the same forward pass.
	
	Compared with TAPIR and TAPIS, the proposed framework achieved higher mean phase mAP by 4.34 and 0.21 percentage points, respectively. Its mean video-wise phase F1 exceeded the corresponding results of TAPIR and TAPIS by 7.93 and 3.13 percentage points. The proposed framework also used 29.25\% fewer parameters than TAPIR and 42.11\% fewer parameters than TAPIS. For step recognition, TAPIR and TAPIS reported higher mAP and video-wise F1 scores. These results highlight the remaining challenges of recognizing fine-grained operative activities under strict causal constraints.
	
	OmniRAS~\cite{borgioli2026omniras} uses a visual backbone with approximately two billion parameters. Its best phase mAP (85.34\%) and step mAP (57.85\%) on GraSP were obtained with different fine-tuning configurations, using full fine-tuning for phases and fine-tuning only the last four blocks for steps. Given its scale and the use of separate configurations for the two peak scores, we include OmniRAS as a supplementary reference for large-scale surgical foundation models outside the main comparison of lightweight online recognition methods.

	\subsection{Per-Case Performance}
	\label{sec:per-case}
	
	Table~\ref{tab:per-case} summarizes recognition performance across the five official GraSP test cases. The highest and lowest mean scores differed by 16.52 percentage points for phase mAP and 19.00 percentage points for step mAP. The best-performing case also differed by task, with CASE053 leading on both phase metrics and CASE051 on both step metrics.
	
	\begin{table}[pos=htbp]
		\centering
		\caption{Per-case surgical phase and step recognition performance on the five official GraSP test cases. Results are reported as mean $\pm$ standard deviation (\%) across three independent random seeds.}
		\label{tab:per-case}
		
		\small
		\setlength{\tabcolsep}{6pt}
		\renewcommand{\arraystretch}{1.15}
		
		\begin{tabular*}{\linewidth}
			{@{\extracolsep{\fill}}lrrrr@{}}
			\toprule
			Test case
			& Phase mAP
			& Phase F1
			& Step mAP
			& Step F1 \\
			\midrule
			CASE041
			& $75.53 \pm 4.61$
			& $58.66 \pm 8.09$
			& $44.31 \pm 1.06$
			& $31.93 \pm 3.05$ \\
			CASE047
			& $79.82 \pm 1.07$
			& $69.22 \pm 2.72$
			& $58.16 \pm 2.61$
			& $48.10 \pm 6.07$ \\
			CASE050
			& $68.23 \pm 0.51$
			& $58.07 \pm 1.17$
			& $46.35 \pm 2.66$
			& $30.74 \pm 0.91$ \\
			CASE051
			& $83.44 \pm 4.88$
			& $71.03 \pm 7.37$
			& $63.31 \pm 2.47$
			& $49.58 \pm 5.63$ \\
			CASE053
			& $84.75 \pm 1.26$
			& $75.74 \pm 1.77$
			& $57.62 \pm 3.00$
			& $45.70 \pm 1.66$ \\
			\bottomrule
		\end{tabular*}
	\end{table}
	
	Low recognition scores did not always coincide with high variability across runs. CASE050 had both the lowest mean and the smallest standard deviation for phase mAP, phase F1, and step F1. In contrast, phase F1 varied most across runs for CASE041, whereas step F1 varied most for CASE047.
	
\begin{figure}[pos=htbp]
		\centering
		\includegraphics[width=\linewidth]{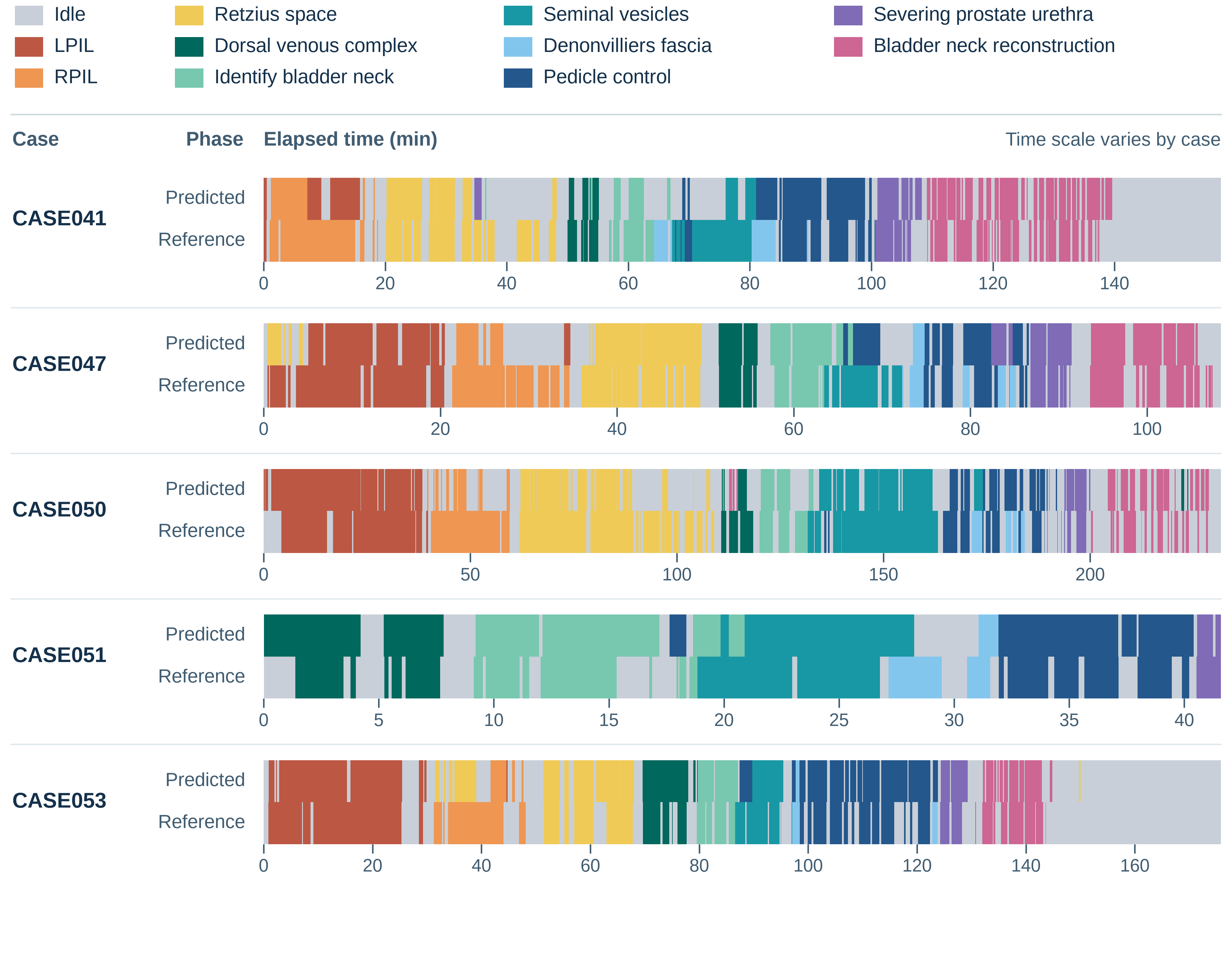}
		\caption{Ground-truth surgical phases and online phase predictions for all five GraSP test cases. The upper and lower rows show predictions and ground truth, respectively. Each panel has its own time scale.}
		\label{fig:phase_timeline}
	\end{figure}

	Figure~\ref{fig:phase_timeline} illustrates how these differences appear over time. In CASE051, predictions closely followed the extended intervals of Seminal Vesicles and Pedicle Control. In CASE050, the model repeatedly predicted Idle during annotated RPIL and Retzius Space intervals. These discrepancies extended into the interior of annotated phases, indicating that errors were not confined to transition boundaries.
	
\begin{figure}[pos=htbp]
		\centering
		\includegraphics[width=\linewidth]{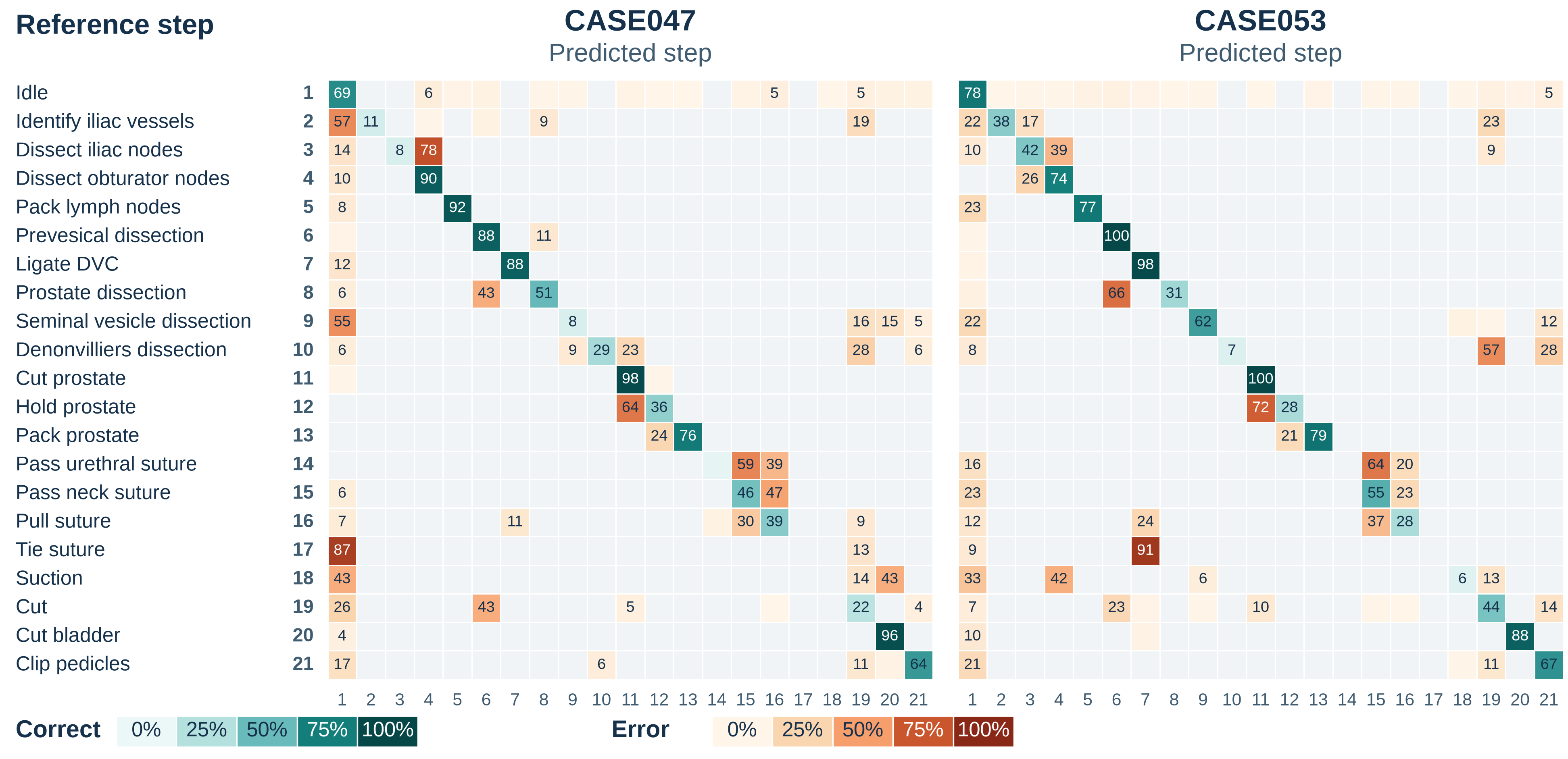}
		\caption{Row-normalized step confusion matrices for CASE047 and CASE053. Rows indicate ground-truth steps and columns indicate predicted steps. Values are percentages within each ground-truth class.}
		\label{fig:step_confusion_matrix}
	\end{figure}

	The row-normalized confusion matrices in Figure~\ref{fig:step_confusion_matrix} show a recurring asymmetry in step recognition. In CASE047 and CASE053, respectively, the model correctly classified 98\% and 100\% of \textit{Cut prostate} frames, yet assigned the same label to 64\% and 72\% of \textit{Hold prostate} frames. It also classified 43\% and 66\% of \textit{Prostate dissection} frames as \textit{Prevesical dissection}. In both cases, high recall for individual steps therefore coexisted with substantial confusion between related activities.
	
	\subsection{Ablation Experiments}
	\label{sec:ablation}
	
	We conducted four groups of experiments to investigate the effects of visual encoder selection, visual and temporal inputs, recurrent state continuity during segmented training, and joint phase and step supervision on surgical workflow recognition. The complete DINOv2-Small joint model served as the baseline for the latter three experiments. Differences between mean scores are expressed in percentage points.

	\subsubsection{Visual Encoder Comparison}
	\label{sec:encoder-comparison}
	
	We compared ConvNeXt-Tiny~\cite{liu2022convnext}, DINOv2-Small, and DINOv2-Large~\cite{oquab2024dinov2} to investigate the effect of encoder choice on recognition performance. The visual projection accommodates differences in encoder output dimensionality, allowing the three visual encoders to be integrated into the shared temporal modeling framework.
	
	\begin{table}[pos=htbp]
		\centering
		\caption{Comparison of visual encoders for causal phase and step recognition on GraSP. Recognition scores are reported as percentages. Latency denotes the average end-to-end inference time per frame. Latency and peak GPU memory usage were measured on an NVIDIA IGX Orin edge computing platform equipped with a single NVIDIA RTX A6000 GPU. Parameter counts represent the complete recognition models. The best result for each metric is shown in bold.}
		\label{tab:encoder-comparison}
		
		\small
		\setlength{\tabcolsep}{3pt}
		\renewcommand{\arraystretch}{1.15}
		
		\begin{tabular*}{\linewidth}
			{@{\extracolsep{\fill}}lrrrrrrr@{}}
			\toprule
			Encoder
			& \shortstack[r]{Phase\\mAP}
			& \shortstack[r]{Phase\\F1}
			& \shortstack[r]{Step\\mAP}
			& \shortstack[r]{Step\\F1}
			& \shortstack[r]{Latency\\(ms)}
			& \shortstack[r]{Peak GPU mem.\\(MiB)}
			& \shortstack[r]{Params.\\(M)} \\
			\midrule
			ConvNeXt-Tiny
			& 68.95
			& 54.86
			& \textbf{49.31}
			& 36.27
			& \textbf{32.53}
			& 192.77
			& 31.44 \\
			DINOv2-Small
			& \textbf{76.93}
			& \textbf{66.55}
			& 48.56
			& \textbf{41.20}
			& 41.44
			& \textbf{118.49}
			& \textbf{25.47} \\
			DINOv2-Large
			& 70.40
			& 57.10
			& 45.32
			& 31.96
			& 57.39
			& 1206.95
			& 308.12 \\
			\bottomrule
		\end{tabular*}
	\end{table}
	
	As shown in Table~\ref{tab:encoder-comparison}, DINOv2-Small achieved the highest phase mAP, phase F1, and step F1. Compared with ConvNeXt-Tiny, DINOv2-Small improved phase mAP and phase F1 by 7.98 and 11.69 percentage points, respectively. For step recognition, DINOv2-Small achieved a 4.93-percentage-point improvement in step F1, while its step mAP was 0.75 percentage points lower.
	
	Compared with DINOv2-Large, DINOv2-Small improved phase mAP and phase F1 by 6.53 and 9.45 percentage points, respectively, and step mAP and step F1 by 3.24 and 9.24 percentage points. These results support the choice of DINOv2-Small for both recognition tasks and suggest that greater encoder capacity alone did not improve recognition with frozen visual features in this setting.

	\subsubsection{Visual and Temporal Inputs}
	\label{sec:ablation-time}
	
	The proposed framework combines projected visual features with learnable elapsed-time embeddings before recurrent temporal modeling. To investigate the individual and complementary contributions of these two inputs, we evaluate three configurations:
	
	\begin{itemize}
		
		\item \textbf{Baseline.}
		Both visual features and elapsed-time embeddings are provided to the GRU.
		
		\item \textbf{Visual-only.}
		The elapsed-time embedding is replaced with a zero vector before concatenation, retaining only the visual representation as an informative input.
		
		\item \textbf{Time-only.}
		The projected visual feature is replaced with a zero vector before concatenation, retaining only the elapsed-time embedding as an informative input.
		
	\end{itemize}
	
	Let $v_t\in\mathbb{R}^{512}$ denote the projected visual representation and $e_t\in\mathbb{R}^{32}$ denote the elapsed-time embedding. The GRU inputs for the three configurations are defined as
	
	\begin{equation}
		u_t =
		\begin{cases}
			[v_t;e_t], & \text{Baseline}, \\
			[v_t;\mathbf{0}_{32}], & \text{Visual-only}, \\
			[\mathbf{0}_{512};e_t], & \text{Time-only},
		\end{cases}
		\label{eq:input-ablation}
	\end{equation}
	
	where $\mathbf{0}_{d}$ represents a zero vector of dimension $d$.
	
	This design preserves the 544-dimensional recurrent input and the temporal architecture across all three configurations.
	
	\begin{table}[pos=htbp]
		\centering
		\caption{Effect of visual features and elapsed-time embeddings on surgical workflow recognition. Results are reported as mean $\pm$ standard deviation (\%) across three independent random seeds. The best mean score for each metric is shown in bold.}
		\label{tab:ablation-time}
		
		\small
		\setlength{\tabcolsep}{6pt}
		\renewcommand{\arraystretch}{1.15}
		
		\begin{tabular*}{\linewidth}
			{@{\extracolsep{\fill}}lrrrr@{}}
			\toprule
			Setting
			& Phase mAP
			& Phase F1
			& Step mAP
			& Step F1 \\
			\midrule
			Baseline (ours)
			& $\mathbf{76.93} \pm 0.87$
			& $\mathbf{66.55} \pm 3.46$
			& $\mathbf{48.56} \pm 0.46$
			& $\mathbf{41.20} \pm 2.73$ \\
			Visual-only
			& $76.47 \pm 1.29$
			& $66.34 \pm 1.83$
			& $47.57 \pm 2.22$
			& $40.60 \pm 2.78$ \\
			Time-only
			& $19.04 \pm 0.43$
			& $7.59 \pm 0.40$
			& $10.44 \pm 0.19$
			& $4.58 \pm 0.66$ \\
			\bottomrule
		\end{tabular*}
	\end{table}
	
	As shown in Table~\ref{tab:ablation-time}, incorporating elapsed-time embeddings into the visual-only model increased mean phase mAP and phase F1 by 0.46 and 0.21 percentage points, respectively, and mean step mAP and step F1 by 0.99 and 0.60 percentage points. These gains were modest relative to the observed variability across runs.
	
	The time-only configuration achieved a phase mAP of $19.04 \pm 0.43$\% and a phase F1 of $7.59 \pm 0.40$\%. Its step mAP and step F1 were $10.44 \pm 0.19$\% and $4.58 \pm 0.66$\%, respectively. Taken together, these results suggest that visual features provide the primary discriminative information, while elapsed-time embeddings serve as an auxiliary cue about procedural progress.

	\subsubsection{Stateful Training with TBPTT}
	\label{sec:ablation-state}
	
	To investigate the contribution of recurrent state continuity during segmented training, we compare the complete model with a variant trained without stateful TBPTT. In the complete model, the final GRU hidden state of each training segment is detached from the computational graph and transferred to the next consecutive segment of the same surgical case. In the ablation variant, the GRU hidden state is reset at each training segment boundary. Both configurations use segmented training with a bounded gradient propagation window. The comparison therefore examines the effect of preserving recurrent information across consecutive training segments.
	
	\begin{table}[pos=htbp]
		\centering
		\caption{Effect of stateful training with TBPTT on surgical workflow recognition. Results are reported as mean $\pm$ standard deviation (\%) across three independent random seeds. Differences are computed as the baseline mean minus the corresponding ablation mean, in percentage points.}
		\label{tab:ablation-state}
		
		\small
		\setlength{\tabcolsep}{6pt}
		\renewcommand{\arraystretch}{1.15}
		
		\begin{tabular*}{\linewidth}
			{@{\extracolsep{\fill}}lrrrr@{}}
			\toprule
			Setting
			& Phase mAP
			& Phase F1
			& Step mAP
			& Step F1 \\
			\midrule
			Baseline (ours)
			& $\mathbf{76.93} \pm 0.87$
			& $\mathbf{66.55} \pm 3.46$
			& $\mathbf{48.56} \pm 0.46$
			& $\mathbf{41.20} \pm 2.73$ \\
			Without stateful TBPTT
			& $69.30 \pm 0.45$
			& $56.98 \pm 3.77$
			& $45.96 \pm 1.82$
			& $38.39 \pm 1.51$ \\
			\midrule
			Difference
			& $+7.63$
			& $+9.57$
			& $+2.60$
			& $+2.81$ \\
			\bottomrule
		\end{tabular*}
	\end{table}
	
	Table~\ref{tab:ablation-state} shows that preserving recurrent states across training segments increased mean phase mAP and phase F1 by 7.63 and 9.57 percentage points, respectively. The corresponding gains in step mAP and step F1 were 2.60 and 2.81 percentage points.
	
	The larger performance differences observed for phase recognition suggest that coarse-grained workflow states are particularly sensitive to the continuity of historical context. Surgical phases often extend across multiple training segments, and resetting the recurrent state at each segment boundary can interrupt the representation of procedural progress. Among the evaluated temporal modeling components, cross-segment recurrent state carryover produced the largest improvements in mean phase recognition performance.

	\subsubsection{Joint versus Single-Task Training}
	\label{sec:joint-training}
	
	To investigate the interaction between the two recognition tasks, we compare the complete joint model with two single-task configurations. The phase-only model is trained to recognize surgical phases, while the step-only model is trained to recognize operative steps.
	
	\begin{table}[pos=htbp]
		\centering
		\caption{Comparison of joint and single-task training on GraSP. Results are reported as mean $\pm$ standard deviation (\%) across three independent random seeds. Differences are computed as the joint model mean minus the corresponding single-task model mean, in percentage points. The best mean score for each metric is shown in bold.}
		\label{tab:joint-vs-single}
		
		\small
		\setlength{\tabcolsep}{6pt}
		\renewcommand{\arraystretch}{1.15}
		
		\begin{tabular*}{\linewidth}
			{@{\extracolsep{\fill}}lrrrr@{}}
			\toprule
			Setting
			& Phase mAP
			& Phase F1
			& Step mAP
			& Step F1 \\
			\midrule
			Full joint model
			& $\mathbf{76.93} \pm 0.87$
			& $\mathbf{66.55} \pm 3.46$
			& $48.56 \pm 0.46$
			& $\mathbf{41.20} \pm 2.73$ \\
			Phase-only
			& $74.95 \pm 1.03$
			& $63.32 \pm 4.58$
			& --
			& -- \\
			Step-only
			& --
			& --
			& $\mathbf{48.85} \pm 1.19$
			& $40.50 \pm 3.02$ \\
			\midrule
			Difference
			& $+1.98$
			& $+3.23$
			& $-0.29$
			& $+0.70$ \\
			\bottomrule
		\end{tabular*}
	\end{table}
	
	As shown in Table~\ref{tab:joint-vs-single}, joint training increased mean phase mAP and phase F1 by 1.98 and 3.23 percentage points relative to phase-only training. Step recognition remained close to the step-only results, with a decrease of 0.29 percentage points in mean step mAP and an increase of 0.70 percentage points in mean step F1.
	
	One possible explanation is that fine-grained step supervision provides additional information about operative activities that helps distinguish broader surgical phases. Conversely, the recognition of individual steps may depend more strongly on detailed visual observations, limiting the additional benefit of coarse-grained phase supervision.

	\subsection{Inference Efficiency}
	\label{sec:inference-efficiency}
	
	We measured the end-to-end cost of generating both predictions in a single forward pass on the NVIDIA IGX Orin platform equipped with an NVIDIA RTX A6000 GPU. End-to-end inference includes visual feature extraction, visual projection, elapsed-time encoding, recurrent state updates, and both phase and step classification heads. As shown in Table~\ref{tab:encoder-comparison}, the DINOv2-Small configuration contained 25.47 million parameters, achieved an average end-to-end inference latency of 41.44\,ms per frame, and required 118.49\,MiB of peak GPU memory.
	
	Relative to DINOv2-Large, the complete DINOv2-Small system reduced parameter count by 91.73\%, peak GPU memory usage by 90.18\%, and average latency by 27.79\%. ConvNeXt-Tiny provided the lowest latency, processing each frame 8.91\,ms faster than DINOv2-Small. The DINOv2-Small system, however, required 38.53\% less peak GPU memory and 18.99\% fewer parameters than the ConvNeXt-Tiny system.
	
	At the evaluation sampling rate of 1\,fps, consecutive model inputs are separated by 1000\,ms. The measured average inference latency of 41.44\,ms occupies approximately 4.14\% of this interval, indicating sufficient average computational capacity to process incoming observations at the evaluated sampling rate on the tested edge platform.

	\section{Discussion and Limitations}
	\label{sec:discussion}
	
	The experimental results highlight the importance of preserving long-term temporal context for online surgical workflow recognition. Maintaining recurrent state continuity across training segments yielded the largest improvements in phase recognition, suggesting that coarse-grained surgical stages depend strongly on preceding procedural context. Elapsed-time embeddings provided modest complementary benefits to visual observations, although the improvements were small relative to the variability across random seeds. Joint phase and step supervision further improved mean phase recognition performance while maintaining comparable step recognition performance, suggesting that fine-grained operative activities provide useful information for identifying broader surgical stages.
	
	The compact visual backbone and shared recurrent architecture enable simultaneous phase and step recognition with a fixed-size temporal state and low inference latency on the evaluated edge computing platform. These properties make the framework suitable for continuous surgical workflow monitoring and may facilitate context-aware intraoperative assistance. In particular, hierarchical workflow predictions could provide procedural context for intelligent endoscope following and task-aware surgical robotic systems~\cite{king2013,wagner2021}.
	
	Several limitations remain. The limited number of independent surgical cases in GraSP and the observed inter-case variability restrict conclusions about generalizability. Frozen visual representations and the sampling rate of 1\,fps may also limit the recognition of subtle or short-duration operative activities. Furthermore, learned elapsed-time patterns may vary across surgeons and institutions. Future work will investigate domain-specific visual representations, improved hierarchical temporal modeling, and validation on larger, more diverse datasets. Prospective evaluation on live surgical video streams is also required to establish robustness and clinical applicability under realistic intraoperative conditions.

	\section{Conclusion}
	\label{sec:conclusion}
	
	We presented a lightweight, strictly causal framework for joint surgical phase and step recognition in robot-assisted radical prostatectomy. The framework combines frame-level visual features from a frozen DINOv2-Small encoder with learnable elapsed-time embeddings and a shared unidirectional GRU. Stateful training with truncated backpropagation through time preserves recurrent continuity across consecutive training segments, while two task-specific classification heads enable simultaneous recognition at different levels of surgical workflow granularity.
	
	On the GraSP dataset, across three independent random seeds, the proposed framework achieved $76.93 \pm 0.87$\% mAP and $66.55 \pm 3.46$\% video-wise F1 for phase recognition, and $48.56 \pm 0.46$\% mAP and $41.20 \pm 2.73$\% video-wise F1 for step recognition. With 25.47 million parameters, the proposed framework achieved an average end-to-end inference latency of 41.44\,ms per frame and a peak GPU memory usage of 118.49\,MiB on an NVIDIA IGX Orin platform equipped with a single NVIDIA RTX A6000 GPU. 
	
	These findings support the feasibility of lightweight, strictly causal, dual-granularity surgical workflow monitoring on an edge computing platform. Future work will investigate more discriminative representations for fine-grained operative activities and generalization across larger and more diverse surgical datasets.

	\section*{Funding}
	
	This work was supported by the ``Open Bidding for Selecting 
	the Best Candidates'' for Artificial Intelligence Medical 
	Device Innovation Tasks of the Ministry of Industry and 
	Information Technology (Grant No.~2025-AIFZZL-02005), 
	the Zhejiang Province Leading Innovation and Entrepreneurship 
	Team Project (Grant No.~2025ZJTD004), 
	and the Hangzhou Leading Innovation and Entrepreneurship 
	Team Project (Grant No.~TD2025011).

	\bibliographystyle{cas-model2-names}
	
	\bibliography{reference}

@inproceedings{czempiel2020tecno,
	author        = {Czempiel, T. and Paschali, M. and Keicher, M. and others},
	title         = {{{TeCNO}: Surgical Phase Recognition with Multi-Stage Temporal Convolutional Networks}},
	booktitle     = {International Conference on Medical Image Computing and Computer-Assisted Intervention},
	year          = {2020},
	series        = {Lecture Notes in Computer Science},
	volume        = {12263},
	pages         = {343--352}
}

@inproceedings{valderrama2022holistic,
	author        = {Valderrama, N. and Ruiz Puentes, P. and Hern{\'a}ndez, I. and others},
	title         = {{Towards Holistic Surgical Scene Understanding}},
	booktitle     = {International Conference on Medical Image Computing and Computer-Assisted Intervention},
	year          = {2022},
	series        = {Lecture Notes in Computer Science},
	volume        = {13437},
	pages         = {442--452}
}

@article{ayobi2025pixelwise,
	author        = {Ayobi, N. and Rodr{\'i}guez, S. and P{\'e}rez, A. and others},
	title         = {{Pixel-Wise Recognition for Holistic Surgical Scene Understanding}},
	journal       = {Medical Image Analysis},
	year          = {2025},
	volume        = {106},
	number        = {},
	pages         = {103726}
}

@inproceedings{perez2024must,
	author        = {P{\'e}rez, A. and Rodr{\'i}guez, S. and Ayobi, N. and others},
	title         = {{{MuST}: Multi-Scale Transformers for Surgical Phase Recognition}},
	booktitle     = {International Conference on Medical Image Computing and Computer-Assisted Intervention},
	year          = {2024},
	series        = {Lecture Notes in Computer Science},
	volume        = {15006},
	pages         = {422--432}
}

@inproceedings{liu2023skit,
	author        = {Liu, Y. and Huo, J. and Peng, J. and others},
	title         = {{{SKiT}: A Fast Key Information Video Transformer for Online Surgical Phase Recognition}},
	booktitle     = {International Conference on Computer Vision},
	year          = {2023},
	volume        = {},
	pages         = {21074--21084}
}

@misc{oh2026surgicalmamba,
	author        = {Oh, S. and Sun, S.},
	title         = {{{SurgicalMamba}: Dual-Path {SSD} with State Regramming for Online Surgical Phase Recognition}},
	howpublished  = {arXiv preprint arXiv:2605.14889},
	year          = {2026},
	eprint        = {2605.14889},
	archivePrefix = {arXiv},
	url           = {https://arxiv.org/abs/2605.14889}
}

@article{demir2023workflow,
	author        = {Demir, K. C. and Schieber, H. and Weise, T. and others},
	title         = {{Deep Learning in Surgical Workflow Analysis: A Review of Phase and Step Recognition}},
	journal       = {IEEE Journal of Biomedical and Health Informatics},
	year          = {2023},
	volume        = {27},
	number        = {11},
	pages         = {5405--5417}
}

@article{ramesh2021mtmstcn,
	author        = {Ramesh, S. and Dall'Alba, D. and Gonzalez, C. and others},
	title         = {{Multi-Task Temporal Convolutional Networks for Joint Recognition of Surgical Phases and Steps in Gastric Bypass Procedures}},
	journal       = {International Journal of Computer Assisted Radiology and Surgery},
	year          = {2021},
	volume        = {16},
	number        = {7},
	pages         = {1111--1119}
}

@article{jin2021tmrnet,
	author        = {Jin, Y. and Long, Y. and Chen, C. and others},
	title         = {{Temporal Memory Relation Network for Workflow Recognition from Surgical Video}},
	journal       = {IEEE Transactions on Medical Imaging},
	year          = {2021},
	volume        = {40},
	number        = {7},
	pages         = {1911--1923}
}

@article{liu2025lovit,
	author        = {Liu, Y. and Boels, M. and Garcia-Peraza-Herrera, L. C. and others},
	title         = {{{LoViT}: Long Video Transformer for Surgical Phase Recognition}},
	journal       = {Medical Image Analysis},
	year          = {2025},
	volume        = {99},
	number        = {},
	pages         = {103366}
}

@article{twinanda2017endonet,
	author        = {Twinanda, A. P. and Shehata, S. and Mutter, D. and others},
	title         = {{{EndoNet}: A Deep Architecture for Recognition Tasks on Laparoscopic Videos}},
	journal       = {IEEE Transactions on Medical Imaging},
	year          = {2017},
	volume        = {36},
	number        = {1},
	pages         = {86--97}
}

@article{jin2018svrcnet,
	author        = {Jin, Y. and Dou, Q. and Chen, H. and others},
	title         = {{{SV-RCNet}: Workflow Recognition from Surgical Videos Using Recurrent Convolutional Network}},
	journal       = {IEEE Transactions on Medical Imaging},
	year          = {2018},
	volume        = {37},
	number        = {5},
	pages         = {1114--1126}
}

@article{oquab2024dinov2,
	author        = {Oquab, M. and Darcet, T. and Moutakanni, T. and others},
	title         = {{{DINOv2}: Learning Robust Visual Features without Supervision}},
	journal       = {Transactions on Machine Learning Research},
	year          = {2024},
	volume        = {},
	number        = {},
	pages         = {}
}

@article{williams1990efficient,
	author        = {Williams, R. J. and Peng, J.},
	title         = {{An Efficient Gradient-Based Algorithm for on-Line Training of Recurrent Network Trajectories}},
	journal       = {Neural Computation},
	year          = {1990},
	volume        = {2},
	number        = {4},
	pages         = {490--501}
}

@inproceedings{liu2022convnext,
	author        = {Liu, Z. and Mao, H. and Wu, C.-Y. and others},
	title         = {{A {ConvNet} for the 2020s}},
	booktitle     = {Conference on Computer Vision and Pattern Recognition},
	year          = {2022},
	volume        = {},
	pages         = {11976--11986}
}

@inproceedings{cui2019classbalanced,
	author        = {Cui, Y. and Jia, M. and Lin, T.-Y. and others},
	title         = {{Class-Balanced Loss Based on Effective Number of Samples}},
	booktitle     = {Conference on Computer Vision and Pattern Recognition},
	year          = {2019},
	volume        = {},
	pages         = {9268--9277}
}

@misc{borgioli2026omniras,
	author        = {Borgioli, L. and Getty, N. and Xiu, W. and others},
	title         = {{{OmniRAS}: Standardizing Foundation Model Training and Evaluation in Robot-Assisted Surgery}},
	howpublished  = {arXiv preprint arXiv:2608.31048},
	year          = {2026},
	eprint        = {2608.31048},
	archivePrefix = {arXiv},
	url           = {https://arxiv.org/abs/2608.31048}
}

@article{li2024surgicalworkflow,
	author        = {Li, Y. and Zhao, Z. and Li, R. and others},
	title         = {{Deep Learning for Surgical Workflow Analysis: A Survey of Progresses, Limitations, and Trends}},
	journal       = {Artificial Intelligence Review},
	year          = {2024},
	volume        = {57},
	number        = {11},
	pages         = {291}
}

@inproceedings{cho2014learning,
	author        = {Cho, K. and van Merrienboer, B. and Gulcehre, C. and others},
	title         = {{Learning Phrase Representations Using RNN Encoder--Decoder for Statistical Machine Translation}},
	booktitle     = {Conference on Empirical Methods in Natural Language Processing},
	year          = {2014},
	volume        = {},
	pages         = {1724--1734}
}

@article{maier2017,
	author        = {Maier-Hein, L. and Vedula, S. S. and Speidel, S. and others},
	title         = {{Surgical Data Science for Next-Generation Interventions}},
	journal       = {Nature Biomedical Engineering},
	year          = {2017},
	volume        = {1},
	number        = {9},
	pages         = {691--696}
}

@article{lalys2014,
	author        = {Lalys, F. and Jannin, P.},
	title         = {{Surgical Process Modelling: A Review}},
	journal       = {International Journal of Computer Assisted Radiology and Surgery},
	year          = {2014},
	volume        = {9},
	number        = {3},
	pages         = {495--511}
}

@article{king2013,
	author        = {King, B. W. and Reisner, L. A. and Pandya, A. K. and others},
	title         = {{Towards an Autonomous Robot for Camera Control During Laparoscopic Surgery}},
	journal       = {Journal of Laparoendoscopic and Advanced Surgical Techniques, Part A},
	year          = {2013},
	volume        = {23},
	number        = {12},
	pages         = {1027--1030}
}

@article{wagner2021,
	author        = {Wagner, M. and Bihlmaier, A. and Kenngott, H. G. and others},
	title         = {{A Learning Robot for Cognitive Camera Control in Minimally Invasive Surgery}},
	journal       = {Surgical Endoscopy},
	year          = {2021},
	volume        = {35},
	number        = {9},
	pages         = {5365--5374}
}

@inproceedings{loukas2019,
	author        = {Loukas, C.},
	title         = {{Surgical Phase Recognition of Short Video Shots Based on Temporal Modeling of Deep Features}},
	booktitle     = {International Conference on Bioimaging},
	year          = {2019},
	volume        = {},
	pages         = {21--29}
}

@article{twinanda2019,
	author        = {Twinanda, A. P. and Yengera, G. and Mutter, D. and others},
	title         = {{{RSDNet}: Learning to Predict Remaining Surgery Duration from Laparoscopic Videos without Manual Annotations}},
	journal       = {IEEE Transactions on Medical Imaging},
	year          = {2019},
	volume        = {38},
	number        = {4},
	pages         = {1069--1078}
}

@misc{ba2016,
	author        = {Ba, J. L. and Kiros, J. R. and Hinton, G. E.},
	title         = {{Layer Normalization}},
	howpublished  = {arXiv preprint arXiv:1607.06450},
	year          = {2016},
	eprint        = {1607.06450},
	archivePrefix = {arXiv},
	url           = {https://arxiv.org/abs/1607.06450}
}

@misc{gelu2016,
	author        = {Hendrycks, D. and Gimpel, K.},
	title         = {{Gaussian Error Linear Units ({GELUs})}},
	howpublished  = {arXiv preprint arXiv:1606.08415},
	year          = {2016},
	eprint        = {1606.08415},
	archivePrefix = {arXiv},
	url           = {https://arxiv.org/abs/1606.08415}
}

@article{dropout2014,
	author        = {Srivastava, N. and Hinton, G. and Krizhevsky, A. and others},
	title         = {{Dropout: A Simple Way to Prevent Neural Networks from Overfitting}},
	journal       = {Journal of Machine Learning Research},
	year          = {2014},
	volume        = {15},
	number        = {56},
	pages         = {1929--1958}
}

@inproceedings{mstcn2019,
	author        = {Abu Farha, Y. and Gall, J.},
	title         = {{{MS-TCN}: Multi-Stage Temporal Convolutional Network for Action Segmentation}},
	booktitle     = {Conference on Computer Vision and Pattern Recognition},
	year          = {2019},
	volume        = {},
	pages         = {3575--3584}
}

@inproceedings{pytorch2019,
	author        = {Paszke, A. and Gross, S. and Massa, F. and others},
	title         = {{{PyTorch}: An Imperative Style, High-Performance Deep Learning Library}},
	booktitle     = {Conference on Neural Information Processing Systems},
	year          = {2019},
	volume        = {32},
	pages         = {8024--8035}
}

@inproceedings{adamw2019,
	author        = {Loshchilov, I. and Hutter, F.},
	title         = {{Decoupled Weight Decay Regularization}},
	booktitle     = {International Conference on Learning Representations},
	year          = {2019},
	volume        = {},
	pages         = {}
}

@inproceedings{sgdr2017,
	author        = {Loshchilov, I. and Hutter, F.},
	title         = {{{SGDR}: Stochastic Gradient Descent with Warm Restarts}},
	booktitle     = {International Conference on Learning Representations},
	year          = {2017},
	volume        = {},
	pages         = {}
}

@inproceedings{pascanu2013,
	author        = {Pascanu, R. and Mikolov, T. and Bengio, Y.},
	title         = {{On the Difficulty of Training Recurrent Neural Networks}},
	booktitle     = {International Conference on Machine Learning},
	year          = {2013},
	series        = {Proceedings of Machine Learning Research},
	volume        = {28},
	pages         = {1310--1318}
}

@inproceedings{szegedy2016,
	author        = {Szegedy, C. and Vanhoucke, V. and Ioffe, S. and others},
	title         = {{Rethinking the {Inception} Architecture for Computer Vision}},
	booktitle     = {Conference on Computer Vision and Pattern Recognition},
	year          = {2016},
	volume        = {},
	pages         = {2818--2826}
}

@inproceedings{gao2021transsvnet,
	author        = {Gao, X. and Jin, Y. and Long, Y. and others},
	title         = {{{Trans-SVNet}: Accurate Phase Recognition from Surgical Videos via Hybrid Embedding Aggregation Transformer}},
	booktitle     = {International Conference on Medical Image Computing and Computer-Assisted Intervention},
	year          = {2021},
	series        = {Lecture Notes in Computer Science},
	volume        = {12904},
	pages         = {593--603}
}

@inproceedings{li2026efficient,
	author        = {Li, L. and Sanmoto, Y. and Goto, Y. and others},
	title         = {{Efficient Surgical Phase Recognition via Compact Transformer Encoding and Recurrent Temporal Modeling}},
	booktitle     = {International Conference on Medical Image Computing and Computer-Assisted Intervention Workshops and Challenges},
	year          = {2026},
	volume        = {},
	pages         = {}
}

@article{choksi2023bringing,
	author        = {Choksi, S. and Szot, S. and Zang, C. and others},
	title         = {{Bringing Artificial Intelligence to the Operating Room: Edge Computing for Real-Time Surgical Phase Recognition}},
	journal       = {Surgical Endoscopy},
	year          = {2023},
	volume        = {37},
	number        = {11},
	pages         = {8778--8784}
}
	
\end{document}